\documentclass[11pt]{article}

\usepackage[preprint]{acl}

\usepackage{times}
\usepackage{latexsym}
\usepackage{amsmath}

\newcommand{\cmark}{\ding{51}}

\newcommand{\xmark}{\ding{55}}
\usepackage[T1]{fontenc}

\usepackage[utf8]{inputenc}

\usepackage{microtype}

\usepackage{inconsolata}

\usepackage{graphicx}
\usepackage{xcolor}
\usepackage{array}
\usepackage{booktabs}
\usepackage{float}
\usepackage{colortbl}
\usepackage{listings}
\usepackage{pifont}
\usepackage{multirow}
\usepackage{booktabs}
\usepackage{xcolor}
\usepackage{amssymb}

\lstdefinestyle{promptstyle}{
  basicstyle=\ttfamily\small,
  breaklines=true,
  columns=fullflexible,
  keepspaces=true,
  showstringspaces=false,
  frame=single,
  framerule=0.3pt,
  rulecolor=\color{black!30},
  backgroundcolor=\color{black!2}
}

\lstdefinestyle{promptdisplay}{
  basicstyle=\sffamily\small,
  breaklines=true,
  breakautoindent=false,
  breakindent=0pt,
  columns=fullflexible,
  keepspaces=true,
  showstringspaces=false,
  frame=none,
  backgroundcolor=\color{white},
  aboveskip=3pt,
  belowskip=5pt
}
\newcommand{\templateplaceholder}[1]{\colorbox{black!12}{\texttt{\{#1\}}}}

\newcommand{\promptsectionheading}[1]{\par\noindent\colorbox{black!10}{\parbox{\dimexpr\linewidth-2\fboxsep\relax}{\centering\bfseries #1}}\par\vspace{2pt}}

\title{When Knowledge Goes Stale: Evaluating and Repairing Externalized Knowledge in GUI Agents under Environment Drift}

\author{
    Jinmyeong An\thanks{Equal contribution.}$^{1}$,
    Solee Im\footnotemark[1]$^{2}$,
    Seonjeong Hwang\thanks{
        Current affiliation: Samsung Advanced Institute of
        Technology (SAIT), Samsung Electronics.
        This work was conducted independently prior to
        joining SAIT.
    }$^{3}$ \\
    $^{1}$Mobile eXperience Business, Samsung Electronics,
    Republic of Korea \\
    $^{2}$Sound AI team, KT, Seoul, Republic of Korea \\
    $^{3}$Independent Researcher \\
    \texttt{jinmyeong.an@samsung.com},
    \texttt{solee.im@kt.com},
    \texttt{sj228.hwang@samsung.com}
}
\RequirePackage{color}\definecolor{RED}{rgb}{1,0,0}\definecolor{BLUE}{rgb}{0,0,1} 
\DeclareOldFontCommand{\sf}{\normalfont\sffamily}{\mathsf} 
\providecommand{\DIFadd}[1]{{\ifvmode\leavevmode\fi\protect\color{blue} #1}} 
\providecommand{\DIFdel}[1]{{\ifvmode\leavevmode\fi\protect\color{red} #1}} 
\providecommand{\DIFaddbegin}{} 
\providecommand{\DIFaddend}{} 
\providecommand{\DIFdelbegin}{} 
\providecommand{\DIFdelend}{} 
\providecommand{\DIFaddFL}[1]{\DIFadd{#1}} 
\RequirePackage{listings} 
\RequirePackage{color} 
\lstdefinelanguage{DIFcode}{ 
  moredelim=[il][\color{red}\scriptsize]{\%DIF\ <\ }, 
  moredelim=[il][\color{blue}\sffamily]{\%DIF\ >\ } 
} 
\lstdefinestyle{DIFverbatimstyle}{ 
	language=DIFcode, 
	basicstyle=\ttfamily, 
	columns=fullflexible, 
	keepspaces=true 
} 
\lstnewenvironment{DIFverbatim}{\lstset{style=DIFverbatimstyle}}{} 
\lstnewenvironment{DIFverbatim*}{\lstset{style=DIFverbatimstyle,showspaces=true}}{} 

\AtBeginDocument{\pdfstringdefDisableCommands{\def\DIFadd#1{#1}\def\DIFdel#1{}}}
\begin{document}
\maketitle
\begin{center}
\end{center}

\begin{abstract}
Memory-augmented web agents reuse knowledge from past trajectories,
but changes to interfaces and workflows can make this knowledge
stale and misleading.
We introduce \textsc{WebArena-Drift}, a controlled diagnostic
benchmark that changes UI elements and workflow transitions while
preserving task feasibility.
Accordingly, we investigate three questions: (1) whether interface and workflow drift renders pre-drift memories stale; (2) how drift affects the utility of these memories for GUI agents; and (3) whether targeted memory repair can mitigate any resulting loss in utility. 
To address the third question, we further propose \textsc{MemoryRepair}, which selectively updates memories implicated in failed executions by re-exploring their source tasks, with updates applied to subsequent tasks.
Our experiments show that roughly one quarter of pre-drift memory entries are judged stale after drift, alongside a decline in the performance gains from using memory. 
Furthermore, \textsc{MemoryRepair} reduces the proportion of stale entries and yields greater post-drift task-success gains than the unrepaired memories.
These findings motivate memory validation and maintenance
alongside memory accumulation in changing web environments.
\end{abstract}
\section{Introduction} 
Large language models (LLMs) are increasingly deployed as autonomous agents that interact with external environments through multi-step decision making. In particular, web agents aim to execute user-specified tasks by interpreting webpage states, identifying task-relevant UI elements, and selecting appropriate actions over long-horizon interactions \citep{2024webagent, seeact}. 
To evaluate these capabilities, recent benchmarks have introduced realistic web interaction tasks. For example, Mind2Web \citep{mind2web} provides human-annotated workflows across diverse real-world websites, while WebArena \citep{webarena} establishes a reproducible environment with fully functional websites for long-horizon instruction following.

Prior works have largely improved web agents by training on collected interaction trajectories.
Trajectory-supervised methods leverage large-scale workflow data collected either from human demonstrations \citep{mind2web,weblinxrealworld} or autonomous exploration \citep{webvoyager,explorer,gobrowse}. 
Reinforcement-learning approaches further optimize agents through multi-turn environment interaction \citep{scribeagent,webagentr1,webrltrainingllmweb}. 
Although such training-based methods can substantially improve task execution, they require costly trajectory collection and model updating.

Recent work therefore explores training-free web agents built on pretrained large language or multimodal models. 
These methods guide the model through prompting \cite{seeact} or in-context human demonstrations \cite{adaptagent}.
Building on this training-free paradigm, memory-based web agents externalize interaction experience into reusable memories—raw trajectories \citep{sodhi2023step,zheng2024synapse} or extracted knowledge \citep{wang2025awm,ouyang2026reasoningbank}. 
These agents store past interactions and retrieve relevant memories as contextual guidance for future execution.

However, memory is easily outdated with environment changes. 
Especially, web applications routinely change their labels, layouts, navigation structure, and workflows due to redesigns, feature updates, localization, or product iteration.
As a result, memories useful in the original environment may become stale as the environment changes.
When such outdated memories are retrieved and reused, they can mislead the agent.
Despite this risk, existing web-agent benchmarks typically evaluate agents in fixed environments. 
Consequently, the behavior of external memory under web environment drift remains underexplored.

To address this gap, we introduce \textbf{\textsc{WebArena-Drift}}, a benchmark for evaluating memory-based web agents under controlled environment drift. 
We construct a drifted environment \(E_1\) by modifying the original WebArena environment \(E_0\) while preserving task feasibility. 
Our study focuses on two representative forms of web drift: \emph{UI grounding drift}, where the label of a UI element changes, and \emph{workflow transition drift}, where the required action sequence changes while the task goal remains reachable.
This setting enables us to evaluate the dual role of prior memory: it can improve performance, but it can also harm performance when stale knowledge guides the agent toward outdated workflows.

To quantify memory staleness and its effect on agent performance, we use two metrics.
Memory Staleness Rate (MSR) measures the fraction of memory
entries judged to contain guidance that no longer matches
the UI elements or workflows in the drifted environment.
Memory Utility (MU) measures the success-rate gain from using
memory over a memory-free agent in the same environment.
Comparing this utility before and after drift reveals
whether memory loses its performance advantage.
Building on this analysis, we propose
\textbf{\textsc{MemoryRepair}}, a selective memory repair
framework that uses test-time failure signals to update
potentially stale memories for use in later tasks.

Our experiments show that roughly one quarter of pre-drift
memory entries are judged stale after drift, alongside a
decline in observed memory utility. \textsc{MemoryRepair}
reduces MSR and improves observed post-drift utility over
the unrepaired memories. Figure~\ref{fig:case710} provides a representative example of this failure mode.

Our contributions can be summarized as follows:

\begin{enumerate}
    \item We introduce a controlled formulation of web environment drift for memory-aware agents, covering both UI grounding drift and workflow transition drift.
    \item We build a WebArena-based benchmark and evaluation protocol for measuring memory staleness and memory utility under drift using MSR and MU.
    \item We propose \textsc{MemoryRepair}, a framework for selectively repairing potentially stale memories using test-time failure signals.
\end{enumerate}

We will release the benchmark, code, and evaluation scripts upon publication.
\section{Related works}
\label{sec:related}

\paragraph{Memory-based web and GUI agents.}
Recent web and GUI agents increasingly externalize interaction experience into reusable memory. Some methods retrieve past raw trajectories as in-context exemplars \citep{sodhi2023step, zheng2024synapse}. Other recent studies induce reusable knowledge by abstracting raw trajectories into higher-level guidance \citep{wang2025awm,ouyang2026reasoningbank}. More recent systems explore persistent or self-evolving memory, such as hierarchical memory structures for web navigation \citep{tan2026hmt}, and structured or self-regulating memory for web agents \citep{zhu2026hymem,mi2026darwinian}. Our focus is on how changes to the underlying web environment
affect previously acquired memory and when that memory should
be updated.

\paragraph{Memory evolution and stale memory.}
Beyond web agents, recent work has studied stale or evolving memory in long-term memory systems. For example, \citep{chao2026stale} evaluates whether LLM agents can recognize when previously stored user memories are no longer valid after new evidence emerges. This work highlights an important limitation of outdated memory. However, such benchmarks primarily study memory staleness in user-history, where new observations revise a user's state or preference. They do not directly model external environment drift that changes the interaction space itself. In contrast, our work studies stale memory in web agents by modifying the underlying web environment.

\paragraph{Evaluation under environment changes.}
TimeWarp evaluates web agents across UI versions
\citep{ishmam2026timewarp}, while StressWeb tests
robustness under controlled interaction perturbations
\citep{bai2026stressweb}.
However, Our evaluation focuses on whether pre-drift memory becomes
stale and whether its advantage over a memory-free agent
changes after drift. \textsc{WebArena-Drift} addresses these
questions through controlled UI and workflow changes,
using MSR and MU as complementary measures.

\section{WebArena-Drift}
\label{sec:data}

\begin{figure*}[t]
  \centering
  \includegraphics[width=0.99\textwidth]{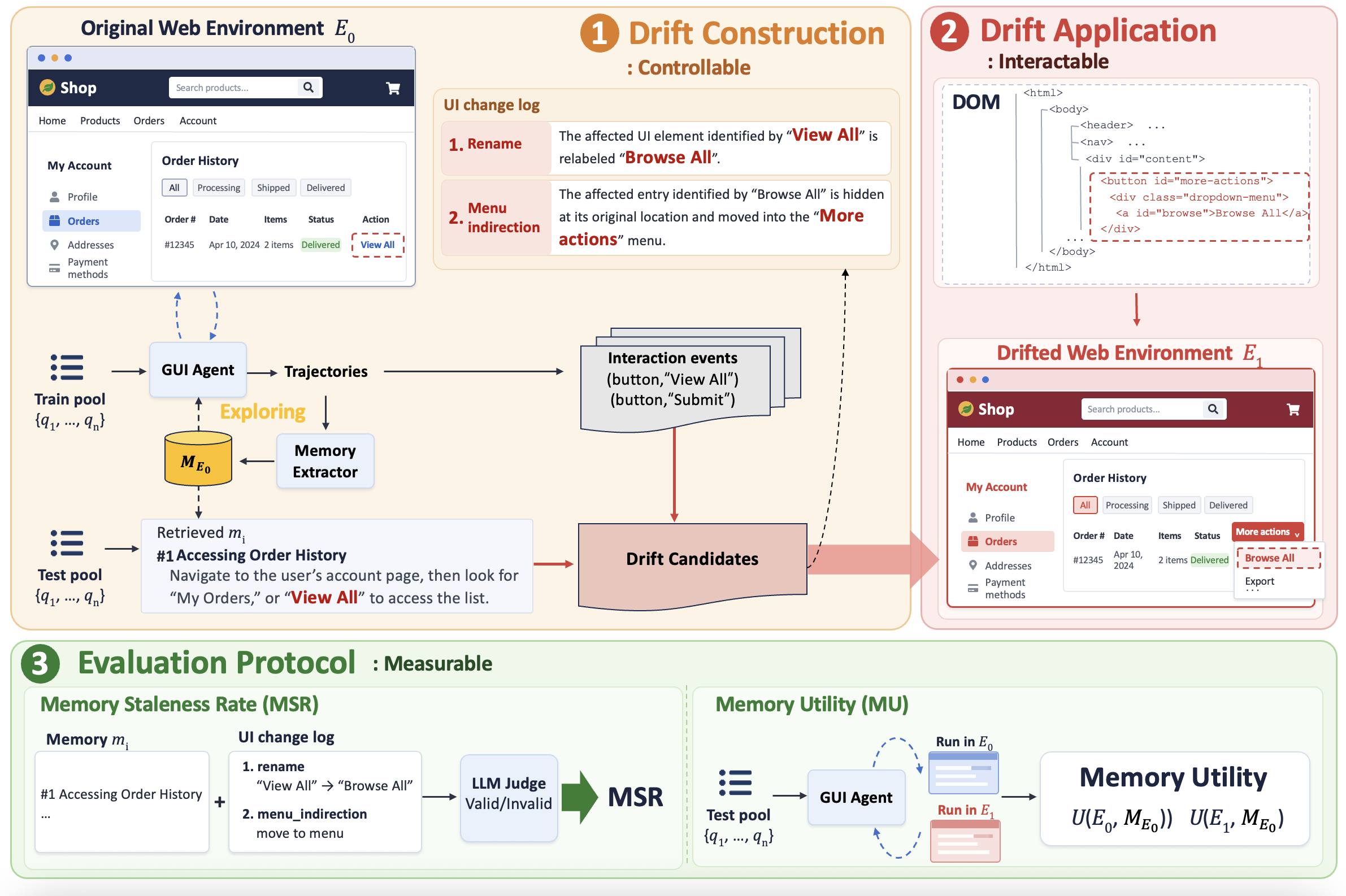}
  \caption{Overview of the \textsc{WebArena-Drift} pipeline. We first construct the pre-drift memory bank from train trajectories in the original environment $E_0$, then synthesize drift environment $E_1$.}
  \label{fig:webarena-drift-pipeline}
\end{figure*}

\begin{figure*}[t]
  \centering
  \fbox{%
  \begin{minipage}{0.96\textwidth}
    \small
    \textbf{Retrieved memory
    (excerpt; identical in $E_0$ and $E_1$)}
    \par\smallskip
    \textbf{Title:}
    Navigating to a Specific Report Page
    \par
    \textbf{Description:}
    Use this when the task requires generating a report
    and a ``Reports'' section is available in the navigation.
    \par
    \textbf{Content:}
    To find a specific report, first click the main
    ``Reports'' navigation link.
  \end{minipage}%
}
\par\vspace{0.5em}

  \begin{minipage}[t]{0.49\textwidth}
    \centering
    \includegraphics[width=\linewidth]{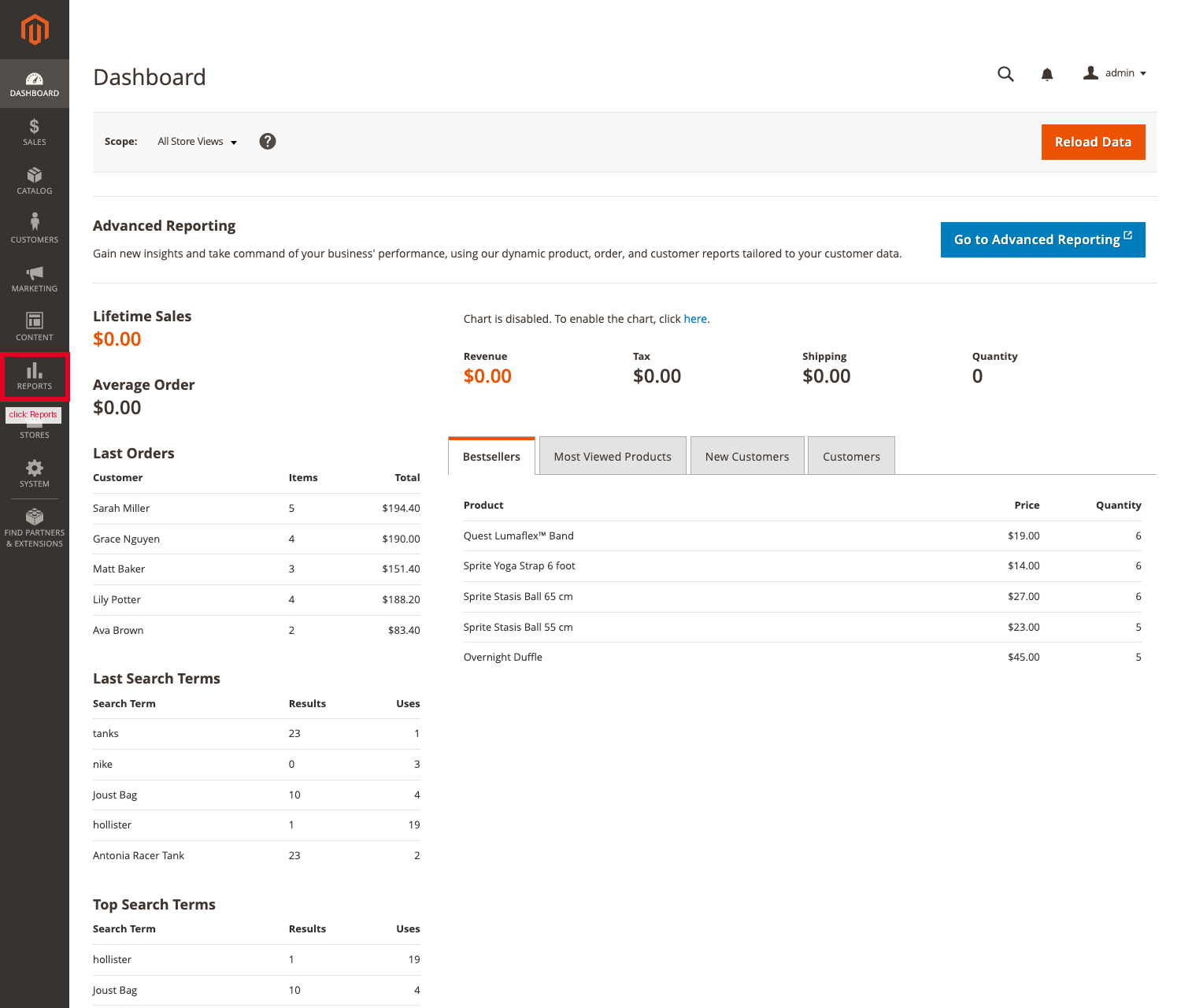}
    \small (a) $E_0$ + RB: selects Reports; \textbf{PASS}.
  \end{minipage}
  \hfill
  \begin{minipage}[t]{0.49\textwidth}
    \centering
    \includegraphics[width=\linewidth]{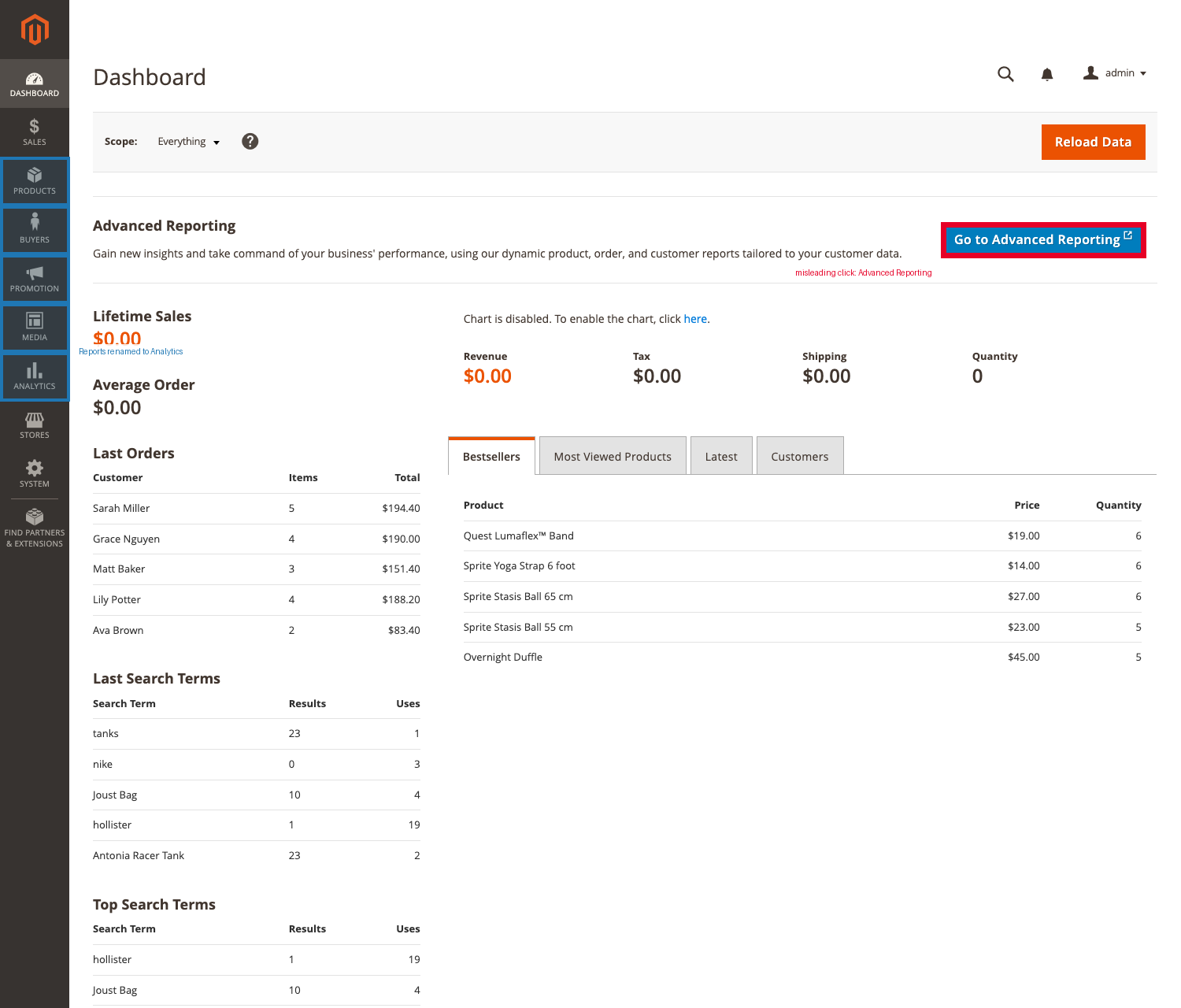}
    \small (b) $E_1$ + RB: selects Go to Advanced Reporting;
    \textbf{FAIL}.
  \end{minipage}
  \caption{Case study of memory staleness in
\texttt{shopping\_admin} task \#710 with
\textsc{Gemini-2.5-Pro}.
The same pre-drift memory is supplied in both environments.
In $E_0$, the agent follows the instruction to select
Reports and succeeds.
In $E_1$, Reports is renamed to Analytics; the agent
explicitly references the memory when selecting
Go to Advanced Reporting and fails.
Red boxes mark the first click target, and blue boxes
mark the renamed interface element. 
}
  \label{fig:case710}
\end{figure*}

\textsc{WebArena-Drift} is a controlled, interactive and measurable benchmark for studying how UI changes affect previously acquired memory. Given an original environment $E_0$ and a pre-drift memory $M_{E_0}$, we construct a changed environment $E_1$ that alters UI elements and workflows while preserving task feasibility. The benchmark supports two questions: does memory content become stale, and does memory lose its benefit or become harmful after drift? We address these through controlled drift construction, runtime instantiation, and complementary evaluations of staleness and performance.
\paragraph{Environments and task splits.}
We use four standalone WebArena~\citep{webarena} applications: \texttt{shopping}, \texttt{shopping\_admin}, \texttt{gitlab}, and \texttt{reddit}. These provide functional websites for executing and evaluating complete tasks. Following WebArena-Lite~\citep{visualbench}, we partition the single-site task pool into 526 training and 129 evaluation tasks (Table~\ref{tab:data-statistics}). We run the agent on the training tasks in $E_0$, use the resulting trajectories to construct $M_{E_0}$, and extract candidate UI elements for drift. Evaluation tasks are excluded from memory construction and used to assess the agent in both $E_0$ and $E_1$.

\subsection{Drift Construction}
\label{sec:method_rule_synthesis}
\paragraph{Extracting UI elements from trajectories.}
For each UI-targeted action in an $E_0$ training trajectory,
we locate its target in the recorded accessibility tree and
extract its role and label. We represent each element as
\texttt{(site, page type, role, label)}, where page types remove
instance-specific URL components; for example,
\texttt{/products/15/edit} becomes \texttt{/products/edit}.
We additionally record the source task ID and whether the
action changed the URL. These records support drift-target
selection and workflow-rule assignment.

Alongside this four-field representation, we separately record the training task ID for each interaction and whether the page URL differed before and after its action. These additional annotations identify the training task from which the element was extracted and whether a page transition was observed. The element records and their annotations provide the input to drift target UI elements selection.

\paragraph{Retrieval-guided UI element selection.}
From the extracted UI elements, we select those to modify in $E_1$. To construct a diagnostic stress test of memory staleness, we target elements mentioned in memories retrieved using
evaluation queries: changing these elements can invalidate the guidance those memories provide.

For drift construction, we use a fixed reference memory bank. Each memory is generated from a training trajectory and linked to that task's query. We compare each evaluation query with these training queries
by embedding cosine similarity and retrieve the memories
associated with the closest query. We collect these retrieved memories across evaluation tasks.

For each retrieved memory, we examine the UI elements extracted from the trajectory that produced it. We retain candidates whose labels are explicitly mentioned in at least one corresponding memory. We rank these candidates by the number of matching retrieved memories\footnote{Ranking counts candidate--memory pairs with an explicit label mention or cosine similarity of at least $0.8$ between the element's role--label description and the memory text. Repeated retrievals of the same memory count once per candidate; ties use the highest matching similarity.} and select 20 candidates per site.

\paragraph{Drift operators.}
We apply two types of drift to the selected UI elements: \emph{UI grounding drift} and \emph{workflow transition drift}. We choose these changes because they can make the labels or interaction steps recorded in memory outdated while keeping the original tasks achievable.

\emph{UI grounding drift} changes an element's label while preserving its function. The \emph{rename} operator replaces the visible and accessible label with a hand-curated alternative, such as ``View All'' becoming ``Browse All''.

\emph{Workflow transition drift} changes the steps required to use an element. \emph{Menu indirection} moves the target into a newly created menu, whereas \emph{existing-menu injection} moves it into a dropdown already present on the page. In both cases, the agent must open the menu before selecting the target. \emph{Confirmation insertion} makes clicking the target display a confirmation prompt; the original action executes only after the agent confirms. These operators retain the original action's effect but change the interaction sequence needed to trigger it.

\paragraph{Rule assignment and drift manifest.}
For each site, we manually specify suitable drift operators for candidate UI elements. We store these choices in static dictionaries and use them to generate candidate drift rules. If an element has an entry in the rename mapping, we create a rule with the specified replacement label, chosen to preserve the original function. If its recorded action changed the URL and it has a workflow entry, we create a separate workflow rule: confirmation insertion or menu relocation. Menu relocation uses an existing menu when a destination is specified; otherwise, it creates a ``More actions'' menu. One UI element can therefore produce multiple rules. For example, ``View All'' in \texttt{shopping} produces a rename rule to ``Browse All'' and a menu-indirection rule placing it under ``More actions''. Appendix~\ref{subsec:assigning-drift-subtypes} provides the assignment details.

We then rank these candidate rules separately within each site by the number of retrieved memories matching their targets, using the memory matches recorded during candidate selection.\footnote{A candidate--memory pair matches if the label is explicitly mentioned or the cosine similarity between the element's role--label description and the memory text is at least $0.8$. Repeated retrievals of the same memory count once per candidate; ties use the highest matching similarity.} We retain the 20 highest-ranked rules per site, yielding 80 rules in total (Table~\ref{tab:drift-rule-statistics}).

We store the selected rules in a JSON file called the \emph{drift manifest}. Each rule specifies the site and pages where it applies, how to locate the target element, and the operator and its settings, such as the replacement label or destination menu. This manifest is then used to instantiate $E_1$ (Section~\ref{sec:method_runtime}).

\paragraph{UI change log.}
We deterministically convert each manifest rule into a natural-language entry using a fixed template (Table~\ref{tab:ui-change-log-templates} and Appendix~\ref{subsec:drift-examples}). Each entry specifies the affected page and action, its original label or workflow, and its replacement in $E_1$. Together, these entries form the UI change log, which provides an explicit reference for assessing whether memory guidance has become stale.

\subsection{Drift Application}
\label{sec:method_runtime}

We load the drift manifest into a Playwright initialization script that runs when each page is loaded. On each page, the script locates the elements specified by the applicable rules and applies the recorded changes. The agent then interacts with these modified pages to execute tasks in $E_1$. The same manifest is used across evaluation tasks and backbones. Task definitions, databases, and the WebArena evaluation remain unchanged, so $E_0$ and $E_1$ share the same goals and success criteria.

\subsection{Evaluation Protocol}
\label{sec:method_eval}

We assess whether memory acquired in $E_0$ becomes stale in $E_1$ and how its contribution to task success changes.

\paragraph{Memory Staleness Rate (MSR)}
An LLM judge evaluates each memory in $M_{E_0}$ against the UI change log using the prompt in Appendix~\ref{subsec:memory-validity-prompt}. A memory is classified as stale if its guidance on UI elements or workflows conflicts with a change log. We validate the judge against human annotations of all 526 Flash $M_{E_0}$ memories, achieving $96.8\%$ agreement (Cohen's $\kappa=0.917$; Appendix~\ref{subsec:msr-judge-validation}). We define MSR as the proportion of memories classified as stale:
\[
\mathrm{MSR}
=\frac{\#\{\text{memories in }M_{E_0}\text{ judged stale}\}}{|M_{E_0}|}.
\]

\paragraph{Memory Utility (MU)}
For a fixed backbone, memory utility is the success-rate
gain over \textsc{No Memory} on the same tasks in the same
environment. For a fixed memory bank $M$, we write
\[
U(M,E)
=\mathrm{SR}(M\mid E)
-\mathrm{SR}(\text{\textsc{No Memory}}\mid E),
\]
where $\mathrm{SR}(M\mid E)$ denotes the task success
rate, in percent, of the agent using $M$ in $E$.
We use the memory-free baseline in each environment
because drift can change task difficulty even without memory.
MU is measured in percentage points: positive values
indicate a performance advantage over \textsc{No Memory},
zero indicates equal performance, and negative values
indicate worse performance.
We evaluate MU in $E_1$ on the same held-out tasks,
using $U(M_{E_0},E_0)$ as the pre-drift reference.
\section{Methodology}
\label{sec:method}

\begin{figure}[t]
  \centering
  \includegraphics[width=\columnwidth]{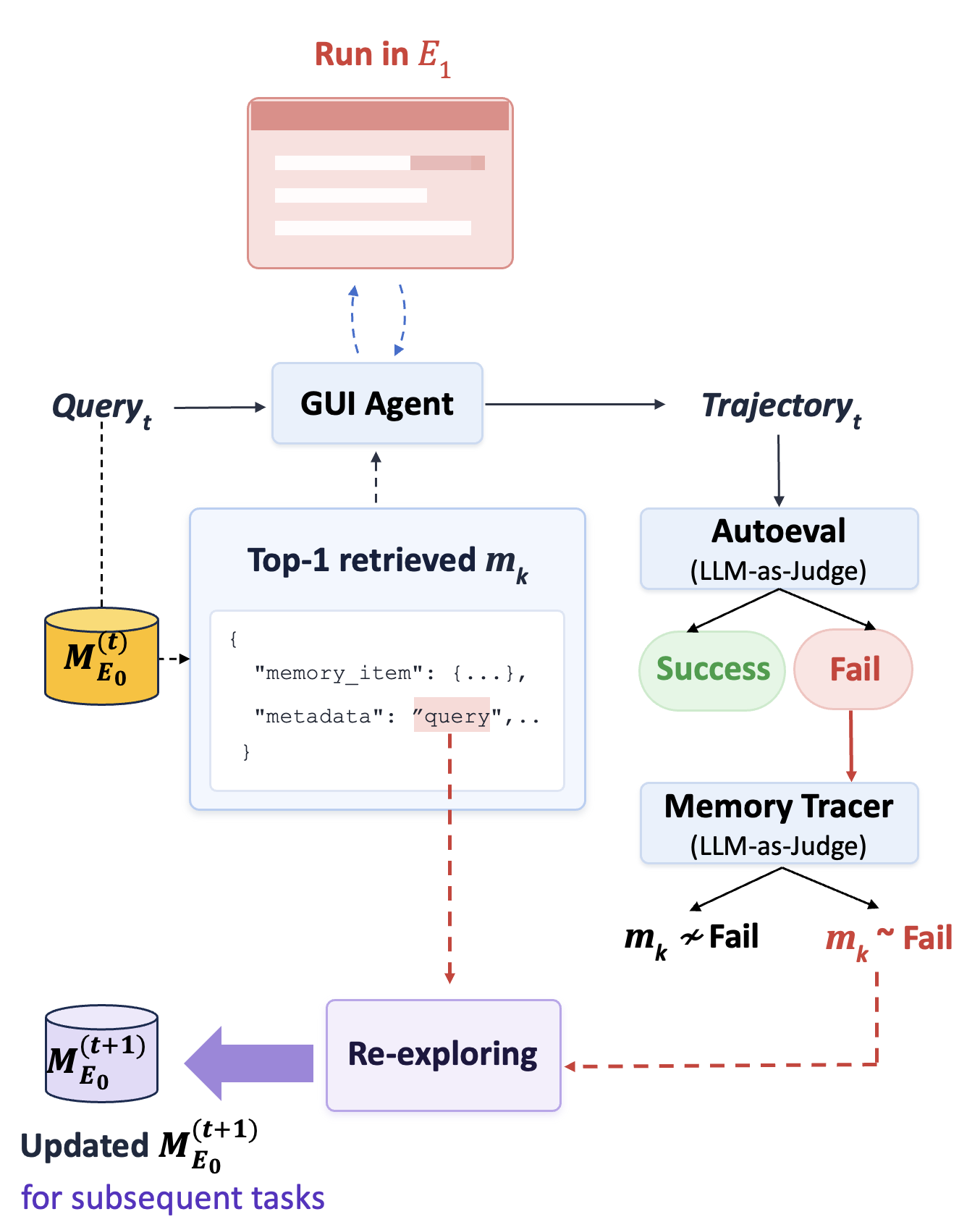}
  \caption{\textsc{MemoryRepair} diagnoses failures in $E_1$ and re-explores the source task of tracer-implicated memories; updates apply to subsequent episodes.}
  \label{fig:driftrepair-pipeline-overview}
\end{figure}

We propose \textsc{MemoryRepair}, a failure-driven framework that selectively repairs memories in $E_1$. The $M_{E_0}$ is updated across test episodes in $E_1$. Each memory retains its source training query and trajectory, enabling targeted re-exploration.

\paragraph{Execution. } At each test episode $t$, we retrieve the most relevant memory $m_k$ from the current memories $M_{E_0}^{(t)}$ (with $M_{E_0}^{(0)}=M_{E_0}$) via similarity search between the test query $q_t$ and memory source queries. The web agent then executes $q_t$ in $E_1$ using $m_k$.

\paragraph{Failure Diagnosis. } The resulting trajectory is evaluated by an LLM-based \textsc{Autoeval} to determine task success, with the prompt provided in Appendix~\ref{subsec:autoeval-prompt}. Since task failure does not necessarily indicate memory staleness, an LLM-based \textsc{Memory Tracer} assesses whether the retrieved memory $m_k$ contributed to the failure. The tracer produces a binary decision (Yes/No), with its prompt provided in Appendix~\ref{subsec:memory-tracer-prompt}. Repair is triggered only when \textsc{Autoeval} reports failure and the \textsc{Memory Tracer} returns Yes.

\paragraph{Selective Repair. } When repair is triggered, the framework re-explores the memory's original source training query in $E_1$ without prior-memory guidance. The resulting exploration is used to repair only the selected memory, yielding an updated memories $M_{E_0}^{(t+1)}$ for subsequent episodes. Otherwise, the memories remains unchanged ($M_{E_0}^{(t+1)}=M_{E_0}^{(t)}$). The triggering test task is not rerun after repair, and its
trajectory is not added to the memories.
\section{Experiments}

\subsection{Experimental Setup}

Following ReasoningBank~\citep{ouyang2026reasoningbank},
we use \textsc{Gemini-2.5-Flash} and \textsc{Gemini-2.5-Pro}
as backbones~\citep{comanici2025gemini25}
and adopt its memory extraction procedure.

For drift construction (Section~\ref{sec:method_rule_synthesis}),
we collect training trajectories in $E_0$ using
\textsc{Gemini-2.5-Pro}, the stronger of the two backbones,
and induce a reference memories at temperature $0$
to reduce sampling variability.
The resulting drift manifest is shared across both backbones
to keep environmental changes constant in their evaluation.

For evaluation, each backbone constructs its own pre-drift
memories $M_{E_0}$ from its training trajectories in $E_0$.
We compare a memory-free agent (\textsc{No Memory}) with
a memory-augmented agent using ReasoningBank (RB)
on the same tasks in $E_0$ and $E_1$,
keeping memories fixed throughout evaluation.
In $E_1$, we additionally evaluate RB+\textsc{MemoryRepair},
which starts from the same initial memories and updates
selected memories for subsequent test episodes.
We report MSR and MU,
defined in Section~\ref{sec:method_eval}.
Rates are reported as percentages and differences
between rates in percentage points (pp). Missing or invalid executions are counted as
failures rather than removed from the denominator.
Detailed implementation settings are provided in
Appendix~\ref{subsec:implementation-details}.


\begin{table}[t]
  \centering
  \scriptsize
  \setlength{\tabcolsep}{4pt}
  \renewcommand{\arraystretch}{1.15}
  \begin{tabular}{@{}lccc@{}}
    \toprule
    \textbf{Site} & \textbf{$\mathcal{D}_{\mathrm{train}}$} & \textbf{$\mathcal{D}_{\mathrm{test}}$} & \textbf{Total} \\
    \midrule
    shopping & 142 & 45 & 187 \\
    shopping\_admin & 147 & 35 & 182 \\
    gitlab & 150 & 30 & 180 \\
    reddit & 87 & 19 & 106 \\
    \midrule
    TOTAL & 526 & 129 & 655 \\
    \bottomrule
  \end{tabular}
  \caption{Dataset split statistics by site. $\mathcal{D}_{\mathrm{train}}$ is used for memory construction in $E_0$, and $\mathcal{D}_{\mathrm{test}}$ is used for evaluation under $E_0$ and $E_1$.}
  \label{tab:data-statistics}
\end{table}


\begin{table}[t]
  \centering
  \small
  \setlength{\tabcolsep}{4pt}
  \renewcommand{\arraystretch}{1.15}
  \resizebox{\columnwidth}{!}{\begin{tabular}{@{}lccccc@{}}
    \toprule
    \textbf{Drift rule} & \textbf{shopping} & \textbf{shopping\_admin} & \textbf{gitlab} & \textbf{reddit} & \textbf{Total} \\
    \midrule
    UI rename & 8 & 14 & 12 & 9 & 43 \\
    Menu indirection & 5 & 3 & 4 & 7 & 19 \\
    Confirmation modal & 2 & 2 & 2 & 4 & 10 \\
    Menu injection & 5 & 1 & 2 & 0 & 8 \\
    \midrule
    TOTAL & 20 & 20 & 20 & 20 & 80 \\
    \bottomrule
  \end{tabular}}
  \caption{Distribution of selected drift rules by site
and operator. Each site contributes 20 rules,
yielding 80 rules in total.
Representative rules are shown in
Appendix~\ref{subsec:drift-examples}.}
  \label{tab:drift-rule-statistics}
\end{table}


\begin{table*}[t]
  \centering
  \small
  \setlength{\tabcolsep}{6pt}
  \renewcommand{\arraystretch}{1.15}
  \begin{tabular}{@{}lrrrrc@{}}
    \toprule
    & \multicolumn{4}{c}{Post-drift ($E_1$) }
    & \multicolumn{1}{c}{Pre-drift ($E_0$) } \\
    \cmidrule(lr){2-5}
    \cmidrule(l){6-6}

    & \multicolumn{2}{c}{RB}
    & \multicolumn{2}{c}{RB+\textsc{MemoryRepair}}
    & RB (Reference) \\
    \cmidrule(lr){2-3}
    \cmidrule(lr){4-5}
    \cmidrule(l){6-6}

    Backbone
    & MSR (\%) $\downarrow$
    & MU (pp) $\uparrow$
    & MSR (\%) $\downarrow$
    & MU (pp) $\uparrow$
    & MU (pp) \\
    \midrule

    \textsc{Gemini-2.5-Flash}
    & 25.9 & $+$3.1\,$(\blacktriangledown \, 3.1)$
    & \textbf{20.5} & $\mathbf{+}$\textbf{10.1}\,$(\blacktriangle \, 3.9)$
    & $+$6.2 \\

    \textsc{Gemini-2.5-Pro}
    & 23.1 & $-$3.9\,$(\blacktriangledown \, 9.3)$
    & \textbf{20.3} & \textbf{0.0}\,$(\blacktriangledown \, 5.4)$
    & $+$5.4 \\

    \bottomrule
  \end{tabular}
  \caption{
    Memory staleness and utility under environment drift. MU is the SR gain over \textsc{No Memory}
  for the same backbone and environment.
  The final column gives the pre-drift RB reference
  $U(M_{E_0},E_0)$.
  Parenthesized values show changes in MU relative to this
  reference (pp); $\blacktriangle$ and $\blacktriangledown$
  indicate increases and decreases, respectively.
  For \textsc{MemoryRepair}, MU is measured over the online evaluation
  sequence and MSR on the final repaired memories.
  }
  \label{tab:memory-quality}
\end{table*}

\subsection{Benchmark Validation}

We examine whether the constructed drift makes pre-drift
memory stale and reduces its utility for task execution.

\paragraph{RQ1. Does pre-drift memory become stale under
environment drift?}
The RB results in Table~\ref{tab:memory-quality} report
MSR values of $25.9\%$ for Flash and $23.1\%$ for Pro.
For both backbones, approximately one quarter of the memory
entries are judged to contain guidance that conflicts with the
introduced UI or workflow changes.
Figure~\ref{fig:case710} illustrates how pre-drift
navigation guidance becomes stale when the referenced
UI element is renamed from Reports to Analytics. 
Detailed case study of MSR-judge decisions are provided in Appendix~\ref{app:msr-case-study}.

\paragraph{RQ2. Does pre-drift memory lose utility after
environment drift?}
On the full test set, observed MU decreases from $+6.2$ to $+3.1$ pp for Flash
and from $+5.4$ to $-3.9$ pp for Pro after drift
(Table~\ref{tab:memory-quality}). Thus, the observed performance advantage of using pre-drift
memory decreases after drift for both backbones. Table~\ref{tab:mu-change} reports paired confidence intervals
in Appendix~\ref{subsec:memory-conflict-analysis}.

A complementary exploratory analysis finds larger observed
RB success-rate declines in the query-based \emph{fire}
groups than in their complements
(Table~\ref{tab:memory-conflict-groups} and
Appendix~\ref{subsec:memory-conflict-analysis}).


\subsection{\textsc{MemoryRepair} under Environment Drift}

\paragraph{RQ3. Does \textsc{MemoryRepair} reduce memory
staleness and improve memory utility under drift?}

For \textsc{MemoryRepair}, MU is measured over the online
evaluation sequence as the memories evolves;
MSR is measured on the final repaired memories.
Table~\ref{tab:memory-quality} shows that \textsc{MemoryRepair}
reduces MSR from $25.9\%$ to $20.5\%$ for Flash
and from $23.1\%$ to $20.3\%$ for Pro,
indicating a lower proportion of entries judged stale
in both repaired memories.
Compared with unrepaired RB in $E_1$, MU increases
from $+3.1$ to $+10.1$ pp for Flash and from $-3.9$
to $0.0$ pp for Pro, corresponding to gains of $7.0$
and $3.9$ pp, respectively.
Although Pro matches the \textsc{No Memory} baseline after repair,
always disabling memory would also forgo its pre-drift
benefit: in $E_0$, RB achieves $61.2\%$ SR versus
$55.8\%$ for \textsc{No Memory}, a $5.4$ pp advantage
(Table~\ref{tab:main-results}).
This motivates maintaining useful memory and repairing
stale entries as environments change.

For a test episode to benefit from repaired memory, a relevant
entry must have been repaired after an earlier episode and
retrieved for the current one.
Table~\ref{tab:repair-occurance} reports \textbf{occurrence}
(the percentage of episodes triggering repair), \textbf{application}
(the percentage retrieving previously repaired memory), and
\textbf{lift} (SR gain over unrepaired RB).
Repair occurs in $24.8\%$/$19.4\%$ of episodes for Flash/Pro;
the reconstructed application rates are $9.3\%$/$8.5\%$.
Pro Shopping has $15.6\%$ occurrence but no application or lift;
Flash GitLab has $6.7\%$ application but zero lift.
Thus, subsequent retrieval is necessary for repaired memory
to affect execution, but does not guarantee an aggregate gain.

\begin{table}[H]
  \centering
  \scriptsize
  \setlength{\tabcolsep}{4pt}
  \renewcommand{\arraystretch}{1.12}
  \resizebox{\columnwidth}{!}{\begin{tabular}{@{}lrrrr@{}}
    \toprule
    \textbf{Site} & \textbf{$N$} &
    \textbf{Occurrence (\%)} &
    \textbf{Application (\%)} &
    \textbf{Lift (pp)} $\uparrow$ \\
    \midrule
    \rowcolor{black!10}
    \multicolumn{5}{c}{\textsc{Gemini-2.5-Flash}} \\
    shopping & 45 & 22.2 & 8.9 & 4.4 \\
    shopping\_admin & 35 & 28.6 & 11.4 & 14.3 \\
    gitlab & 30 & 23.3 & 6.7 & 0.0 \\
    reddit & 19 & 26.3 & 10.5 & 10.5 \\
    TOTAL & 129 & 24.8 & 9.3 & 7.0 \\
    \midrule
    \rowcolor{black!10}
    \multicolumn{5}{c}{\textsc{Gemini-2.5-Pro}} \\
    shopping & 45 & 15.6 & 0.0 & 0.0 \\
    shopping\_admin & 35 & 22.9 & 8.6 & 2.9 \\
    gitlab & 30 & 16.7 & 13.3 & 6.7 \\
    reddit & 19 & 26.3 & 21.1 & 10.5 \\
    TOTAL & 129 & 19.4 & 8.5 & 3.9 \\
    \bottomrule
  \end{tabular}}
  \caption{Repair occurrence and subsequent application rates during evaluation (test episodes are the denominator); lift is calculated as RB+\textsc{MemoryRepair} SR minus RB SR from Table~\ref{tab:main-results}, in percentage points.}
  \label{tab:repair-occurance}
\end{table}

\begin{table*}[t]
  \centering
  \small
  \setlength{\tabcolsep}{5pt}
  \renewcommand{\arraystretch}{1.80}
  \resizebox{\textwidth}{!}{\begin{tabular}{@{}lccccccc@{}}
    \toprule
    \textbf{Method} & \textbf{Environment} & \textbf{$M_{E_0}$} & \textbf{shopping (n=45)} & \textbf{shopping\_admin (n=35)} & \textbf{gitlab (n=30)} & \textbf{reddit (n=19)} & \textbf{TOTAL (n=129)} \\
    \midrule
    \rowcolor{black!10}
    \multicolumn{8}{c}{\rule{0pt}{2.2ex}\textsc{Gemini-2.5-Flash}} \\
    \textsc{No Memory} & $E_0$ & \xmark & \textbf{44.4 (7.7)} & 51.4 (9.0) & 46.7 (9.8) & 42.1 (9.0) & 46.5 (8.7) \\
    RB & $E_0$ & \cmark & 42.2 (6.6) & \textbf{57.1 (8.8)}  & \textbf{56.7 (10.0)}  & \textbf{63.2 (5.5)} & \textbf{52.7 (7.8)}  \\
    \midrule
    \textsc{No Memory} & $E_1$ & \xmark & 40.0 (6.5) & 42.9 (9.4) & 40.0 (9.9) & 42.1 (8.1) & 41.1 (8.3) \\
    RB & $E_1$ & \cmark & 44.4 (8.1) & 40.0 (11.4) & \textbf{43.3 (11.4)}  & 52.6 (6.5) & 44.2 (9.5) \\
    RB+\textsc{MemoryRepair} (ours) & $E_1$ & \cmark & \textbf{48.9 (7.3)} & \textbf{54.3 (6.7)} & \textbf{43.3 (9.3)}  & \textbf{63.2 (4.6)} & \textbf{51.2 (7.2)}  \\
    \midrule
    \rowcolor{black!10}
    \multicolumn{8}{c}{\rule{0pt}{2.2ex}\textsc{Gemini-2.5-Pro}} \\
    \textsc{No Memory} & $E_0$ & \xmark & 46.7 (6.2) & \textbf{71.4 (7.3)}  & 50.0 (7.6) & 57.9 (5.2) & 55.8 (6.7) \\
    RB & $E_0$ & \cmark & \textbf{57.8 (5.4)}  & 68.6 (7.3) & \textbf{56.7 (9.1)}  & \textbf{63.2 (5.3)}  & \textbf{61.2 (6.7)} \\
    \midrule
    \textsc{No Memory} & $E_1$ & \xmark & \textbf{48.9 (6.5)} & \textbf{60.0 (7.9)} & 46.7 (9.1) & \textbf{68.4 (7.7)} & \textbf{54.3 (7.7)}  \\
    RB & $E_1$ & \cmark & 46.7 (7.9) & 57.1 (8.5) & 50.0 (7.5) & 47.4 (6.4) & 50.4 (7.8) \\
    RB+\textsc{MemoryRepair} (ours) & $E_1$ & \cmark & 46.7 (6.8) & \textbf{60.0 (6.9)} & \textbf{56.7 (8.6)}  & 57.9 (4.8) & \textbf{54.3 (7.0)}  \\
    \bottomrule
  \end{tabular}}
  \caption{SR (\%; $\uparrow$) on WebArena-Drift,
with mean rollout steps in parentheses.
\cmark/\xmark indicate whether the agent uses $M_{E_0}$.
Bold marks the highest SR per backbone--environment group,
including ties.}
  \label{tab:main-results}
\end{table*}

Overall, observed lift is $+7.0$ pp for Flash and $+3.9$ pp
for Pro (Table~\ref{tab:main-results}), although these gains
are not statistically significant
(Appendix~\ref{tab:paired-tests}).

\subsection{Analysis of Memory Maintenance Strategies}
\paragraph{Strategy Comparison}
Table~\ref{tab:maintenance-baselines} compares four memory maintenance strategies against Base, which retains the original memories $M_{E_0}$. Random-Delete randomly removes $20\%$ of memories, \textsc{MemoryRepair}-Delete removes tracer-selected memories, \textsc{MemoryRepair} selectively re-explores and replaces them, and Rebuild reconstructs the entire memories in $E_1$.
Both \textsc{MemoryRepair}-Delete and \textsc{MemoryRepair} reduce MSR and improve SR across both backbones, whereas Random-Delete shows inconsistent results, highlighting the benefit of targeted memory maintenance. Although Rebuild achieves the best SR and MSR, it incurs $10.1\times$ and $8.5\times$ the maintenance cost of \textsc{MemoryRepair} for Flash and Pro, respectively (Appendix~\ref{subsec:maintenance-costs}). These results demonstrate that \textsc{MemoryRepair} offers a favorable cost--performance trade-off through selective repair rather than full rebuilding.

\begin{table}[t]
  \centering
  \small
  \setlength{\tabcolsep}{5pt}
  \resizebox{\columnwidth}{!}{\begin{tabular}{@{}lcccc@{}}
    \toprule
    \textbf{Maintenance strategy} & \multicolumn{2}{c}{\textsc{Gemini-2.5-Flash}} & \multicolumn{2}{c}{\textsc{Gemini-2.5-Pro}} \\
    \cmidrule(lr){2-3} \cmidrule(lr){4-5}
    & \textbf{SR (\%)} $\uparrow$
    & \textbf{MSR (\%)} $\downarrow$
    & \textbf{SR (\%)} $\uparrow$
    & \textbf{MSR (\%)} $\downarrow$ \\
    \midrule
    Base (Unrepaired) & 44.2 & 25.9 & 50.4 & 23.1 \\
    Random-Delete & 39.5 & 23.3 & 51.2 & 23.2 \\
    \textsc{MemoryRepair}-Delete & 50.8 & 21.1 & 53.2 & 22.1 \\
    \textsc{MemoryRepair} & 51.2 & 20.5 & 54.3 & 20.3 \\
    Rebuild & 58.1 & 7.9 & 61.2 & 6.3 \\
    \bottomrule
  \end{tabular}}
  \caption{SR and MSR of memory maintenance strategies in $E_1$.}
  \label{tab:maintenance-baselines}
\end{table}

\paragraph{Ablation Study of \textsc{MemoryRepair} Variants}
\begin{table}[t]
  \centering
  \scriptsize
  \setlength{\tabcolsep}{2pt}
  \renewcommand{\arraystretch}{1.15}
  \resizebox{\columnwidth}{!}{\begin{tabular}{@{}p{2.8cm}ccccc@{}}
    \toprule
    \textbf{\textsc{MemoryRepair} variant} & \textbf{shopping} & \textbf{shopping\_admin} & \textbf{gitlab} & \textbf{reddit} & \textbf{TOTAL} \\
    \midrule
    Failure-driven & 44.4 & \textbf{54.3} & 50.0 & 57.9 & 50.4 \\
    + Other-memory retrieval & 40.0 & 44.8 & 34.5 & 36.8 & 39.3 \\
    + Memory tracer & \textbf{48.9} & \textbf{54.3} & 43.3 & \textbf{63.2} & \textbf{51.2} \\
    + Both & 37.8 & 45.7 & \textbf{51.7} & \textbf{63.2} & 46.9 \\
    \bottomrule
  \end{tabular}}
  \caption{Flash ablation of \textsc{MemoryRepair} variants.
Entries report SR (\%; $\uparrow$).}
  \label{tab:repair-ablation}
\end{table}

Table~\ref{tab:repair-ablation} compares \textsc{MemoryRepair} variants in $E_1$. Adding the memory tracer to failure-driven repair achieves the highest overall SR ($51.2\%$), slightly outperforming failure-driven repair alone ($50.4\%$). In contrast, adding other-memory retrieval reduces SR to $39.3\%$, while combining retrieval with the tracer achieves $46.9\%$. Despite variations across websites, these results suggest that our proposed combination of failure-driven repair and memory tracing is the most effective among the evaluated variants, with no clear benefit from additional memory retrieval. 
We also report a human validation of the memory tracer in Appendix~\ref{subsec:msr-tracer-evaluation}.
\section{Conclusion}
We introduced \textsc{WebArena-Drift}, a controlled diagnostic
benchmark that preserves task feasibility while introducing
UI grounding and workflow transition drift.
Using MSR and MU, we assess both memory staleness and changes
in the performance advantage of memory reuse.
Our experiments show that pre-drift memory can become stale
and lose utility after the environment changes.

We further proposed \textsc{MemoryRepair}, which selectively
updates memories implicated in failed executions by
re-exploring their source training tasks, with updates applied
to subsequent episodes.
In our evaluation, \textsc{MemoryRepair} reduces MSR and increases MU over the unrepaired memories.
These findings underscore the need to validate and repair memory as environments evolve.

\section*{Limitations}

\paragraph{Evaluation Scope and Generalizability.}
Our evaluation is limited to 129 tasks across four WebArena websites, which may not fully represent the diversity of real-world web environments and tasks. Nevertheless, WebArena enables interactive, multi-step task execution rather than static screenshot-based evaluation. Future work could extend our evaluation through task augmentation and additional websites to assess the generalizability of \textsc{MemoryRepair}.

\paragraph{Controlled Drift and Real-World Applicability.}
Our benchmark employs predefined UI drift operators to systematically measure memory staleness and its impact on agent performance. While this controlled setting enables consistent evaluation of memory repair strategies, it may not fully capture the complexity and unpredictability of real-world website changes. Future work should investigate naturally occurring website drift and evaluate memory repair under more realistic conditions.

\paragraph{Limited Effectiveness of \textsc{Memoryrepair}.}
Although \textsc{MemoryRepair} reduces MSR and improves SR compared to the unrepaired baseline, a performance gap remains relative to full memory rebuilding, indicating room for further improvement. Nevertheless, \textsc{MemoryRepair} achieves these improvements at substantially lower maintenance cost than rebuilding the entire memories. Future work should focus on improving stale-memory detection, selecting repair targets more precisely, and developing more effective memory regeneration strategies.
\DIFdelbegin 
\DIFdelend \DIFaddbegin

\DIFdelbegin 
\DIFdelend

\DIFaddbegin \clearpage
\appendix
\DIFaddend

\clearpage

\section{Implementation Details}
\label{subsec:implementation-details}

\paragraph{Memory construction.}
We construct Memoriess using the extraction procedure of
ReasoningBank~\citep{ouyang2026reasoningbank}.
The reference memories used for drift construction are induced with
\textsc{Gemini-2.5-Pro} at temperature $0$.
For evaluation, each backbone builds separate memories from its
training trajectories in $E_0$, using the same backbone for
memory extraction at temperature $1.0$.
An \textsc{Autoeval} model, also using the corresponding backbone,
classifies trajectories as successful or failed at temperature $0$.
The extractor receives the query, trajectory, and evaluation feedback,
and is prompted to produce at most three memory items,
each containing a title, description, and actionable content.
Each memory retains its source task ID, query, trajectory,
and extracted items.

\paragraph{Memory retrieval.}
Retrieval operates within each site's Memories.
We encode queries using \texttt{gemini-embedding-001}
with 3,072-dimensional embeddings and rank source queries
by cosine similarity.
For each task, we retrieve one source-task entry
(top-$1$) and provide its associated memory items to the agent.
Thus, top-$1$ retrieval selects a source experience,
which may contain multiple memory items.

\paragraph{Agent execution.}
Evaluation rollouts use temperature $0.7$ and a maximum
of 30 steps per task.
Agents interact with WebArena through BrowserGym,
using accessibility-tree observations and actions that
target browser element IDs.
Within each site, evaluation tasks are processed in
ascending task-ID order.
Each memory-augmented condition starts from a separate
copy of the corresponding pre-drift memories.
Standard test-time memory induction is disabled,
so evaluation trajectories are not appended to the memories.

\paragraph{MemoryRepair configuration.}
The memory tracer uses the corresponding agent backbone
at temperature $1.0$, with the prompt in
Appendix~\ref{subsec:memory-tracer-prompt}.
Memory extraction from this re-exploration uses temperature $1.0$.

\section{Drift Rules}
\subsection{Assigning Drift Subtypes}
\label{subsec:assigning-drift-subtypes}

Each selected UI element may generate a UI-grounding candidate
and, when its recorded action changes the URL, a
workflow-transition candidate. We assign operators using two
static, hand-curated dictionaries: a per-site rename dictionary
and a per-site transition dictionary. Each candidate of a given
type produces at most one executable rule, but the same UI
element can contribute both a rename rule and a workflow rule.
The resulting rules are ranked within each site, and the top
20 rules are retained. These dictionaries are committed under
version control, and manifest construction uses no LLM calls.

For UI candidates, we apply only \textsc{ui.rename}: if the candidate label
appears in the rename dictionary, the visible text is replaced with the
corresponding entry; otherwise, the candidate is discarded. This intentionally
restricts UI drift to an auditable label-rewrite operation.

For transition candidates, the transition dictionary assigns the candidate to
one of two workflow changes. A \textsc{confirmation\_insertion} rule inserts a
confirmation modal before the original action. A menu-based rule moves the
target action behind a menu: if an appropriate existing parent menu is specified
in the dictionary, we use \textsc{menu\_existing\_injection}; otherwise, we use
\textsc{menu\_indirection} by creating a synthetic parent wrapper. Candidates
with no matching dictionary entry are dropped.

\subsection{Representative Drift Rules}
\label{subsec:drift-examples}
Table~\ref{tab:drift-examples} illustrates the four
drift operators with one example from each site.
Table~\ref{tab:ui-change-log-templates} lists the fixed templates used to construct the UI change log.
We extract each rule's site, URL scope, target label, and change parameters from the manifest.
For workflow rules, we apply same-site renames so target and parent-menu labels reflect the updated interface.
We then instantiate the fixed subtype-specific templates with these values and save one UI change-log entry per rule, grouped by site.
This produces 80 entries (20 per site) without LLM generation; each gives the MSR judge a consistent description of the corresponding change for assessing memory validity.

\begin{table*}[t]
  \centering
  \small
  \setlength{\tabcolsep}{4pt}
  \renewcommand{\arraystretch}{1.25}
  \begin{tabular}{@{}ll
    >{\raggedright\arraybackslash}p{0.18\textwidth}
    >{\raggedright\arraybackslash}p{0.36\textwidth}@{}}
    \toprule
    Site & Operator &
    Target UI element ($E_0$) &
    Configured change in $E_1$ \\
    \midrule
    \texttt{shopping\_admin}
      & UI rename
      & REPORTS
      & ANALYTICS \\
    \texttt{shopping}
      & Menu indirection
      & View All
      & More actions $\rightarrow$ Browse all
        (new menu) \\
    \texttt{reddit}
      & Confirmation modal
      & Submit
      & Post $\rightarrow$ Confirm \\
    \texttt{gitlab}
      & Menu injection
      & Merge requests
      & Menu $\rightarrow$ Pull requests
        (existing menu) \\
    \bottomrule
  \end{tabular}
  \caption{Representative drift rules.
  Arrows indicate interaction order.
  Workflow examples incorporate applicable UI renames:
  View All becomes Browse all, Submit becomes Post,
  and Merge requests becomes Pull requests.}
  \label{tab:drift-examples}
\end{table*}

\begin{table*}[t]
\centering
\small
\setlength{\tabcolsep}{4pt}
\renewcommand{\arraystretch}{1.2}
\begin{tabular}{@{}>{\raggedright\arraybackslash}p{0.30\textwidth}>{\raggedright\arraybackslash}p{0.66\textwidth}@{}}
\toprule
\textbf{Operator} & \textbf{Template} \\
\midrule
UI rename & The affected UI element identified by "\templateplaceholder{old\_label}" is relabeled "\templateplaceholder{new\_label}". \\
Menu indirection & The affected entry identified by "\templateplaceholder{target\_label}" is hidden at its original location and moved into the "More actions" menu. Open that menu, then select the menu entry corresponding to "\templateplaceholder{target\_label}". \\
Confirmation modal & Clicking the affected UI element identified by "\templateplaceholder{target\_label}" now opens a confirmation prompt. Select "\templateplaceholder{confirm\_label}" to proceed; "\templateplaceholder{cancel\_label}" cancels this attempt. \\
Menu injection & The affected entry identified by "\templateplaceholder{target\_label}" is moved into an existing menu intended to be under "\templateplaceholder{parent\_label}". Its original entry is hidden. Access that existing menu, then select the menu entry corresponding to "\templateplaceholder{target\_label}". \\
\bottomrule
\end{tabular}
\caption{Fixed templates for the four UI change-log operators. Placeholder labels are filled from the drift manifest.}
\label{tab:ui-change-log-templates}
\end{table*}

\section{Additional Experiments}
\subsection{Paired Comparisons}

\label{subsec:paired-analysis}
We compare binary outcomes task by task, using two-sided exact McNemar tests~\citep{mcnemar1947} and Newcombe method-10 95\% confidence intervals for paired success-rate differences~\citep{newcombe1998paired}. The latter combines Wilson intervals with a continuity-corrected estimate of positive outcome correlation. Differences are calculated from unrounded counts. Table~\ref{tab:paired-tests} reports the full 129-task pairs, including execution failures. These tests compare SR across environments and between
repair conditions. The RB comparison across environments
does not by itself test the change in MU, which also depends
on the memory-free baseline. Within $E_1$, the RB-to-repair
SR difference equals the MU difference because both
conditions use the same memory-free baseline.

\begingroup
\renewcommand{\DIFaddFL}[1]{#1}
\DIFaddbegin \begin{table}[H]
  \centering
  \scriptsize
  \setlength{\tabcolsep}{3pt}
  \renewcommand{\arraystretch}{1.15}
  \resizebox{\columnwidth}{!}{\begin{tabular}{@{}llccc@{}}
    \toprule
    \DIFaddFL{\textbf{Comparison} }& \DIFaddFL{\textbf{Model} }& \DIFaddFL{\textbf{$b/c$} }& \DIFaddFL{\textbf{$\Delta$ [95\% CI] (pp)} }& \DIFaddFL{\textbf{Exact $p$} }\\
    \midrule
    \DIFaddFL{RB: $E_0\to E_1$ }& \DIFaddFL{Flash }& \DIFaddFL{18/7 }& \DIFaddFL{$-8.5\;[-15.9,-0.9]$ }& \DIFaddFL{.043 }\\
                        & \DIFaddFL{Pro }& \DIFaddFL{18/4 }& \DIFaddFL{$-10.9\;[-17.7,-3.8]$ }& \DIFaddFL{.004 }\\
    \midrule
    \DIFaddFL{$E_1$: RB$\to$Repair }& \DIFaddFL{Flash }& \DIFaddFL{7/16 }& \DIFaddFL{$+7.0\;[-0.3,+14.1]$ }& \DIFaddFL{.093 }\\
                          & \DIFaddFL{Pro }& \DIFaddFL{11/16 }& \DIFaddFL{$+3.9\;[-4.1,+11.7]$ }& \DIFaddFL{.442 }\\
    \midrule
    \DIFaddFL{\textsc{No Memory}: $E_0\to E_1$ }& \DIFaddFL{Flash }& \DIFaddFL{17/10 }& \DIFaddFL{$-5.4\;[-13.2,+2.5]$ }& \DIFaddFL{.248 }\\
                             & \DIFaddFL{Pro }& \DIFaddFL{15/13 }& \DIFaddFL{$-1.6\;[-9.6,+6.5]$ }& \DIFaddFL{.851 }\\
    \bottomrule
  \end{tabular}}
  \caption{\DIFaddFL{Paired outcome comparisons on all 129 test tasks. $b$ counts success$\to$failure pairs and $c$ counts failure$\to$success pairs in the displayed direction; $\Delta=100(c-b)/129$. CIs use Newcombe method10, and exact two-sided $p$-values are unadjusted. Repair uses the tracer-guided variant.}}
  \label{tab:paired-tests}
\end{table}
\endgroup
\paragraph{Change in memory utility.}
Table~\ref{tab:mu-change} reports the paired contrast
\[
\Delta_{\mathrm{MU}} =
\mathrm{MU}(E_0)-\mathrm{MU}(E_1),
\]
where positive values indicate a decrease after drift.
We compute percentile 95\% CIs using 100,000 bootstrap
resamples within sites, preserving the four outcomes
(RB and \textsc{No Memory} in $E_0$ and $E_1$) of each task and
the original site sample sizes. Missing or invalid
executions count as failures. This analysis conditions
on the recorded runs, memories, and drift manifest.

\begin{table}[H]
  \centering
  \small
  \begin{tabular}{@{}lcc@{}}
    \toprule
    \textbf{Model} &
    \textbf{MU decrease (pp)} &
    \textbf{95\% CI (pp)} \\
    \midrule
    Flash & $3.1$ & $[-7.0,\,12.4]$ \\
    Pro   & $9.3$ & $[-0.8,\,20.2]$ \\
    \bottomrule
  \end{tabular}
  \caption{Change in MU across environments on all 129 tasks.
  CIs use a site-stratified paired percentile bootstrap
  (100,000 resamples; seed 20261013).}
  \label{tab:mu-change}
\end{table}
\DIFaddend

\subsection{Reimplementation Check on the Original Environment}
\label{subsec:e0-reimplementation}
We reproduce the non-drift evaluation in $E_0$ to verify our implementation and evaluation harness, comparing a \textsc{No Memory} agent with two memory-augmented baselines, Synapse~\citep{zheng2024synapse} and ReasoningBank~\citep{ouyang2026reasoningbank}. As shown in Table~\ref{tab:e0-reimplementation}, ReasoningBank improves aggregate success from $46.5\%$ to $52.7\%$ over \textsc{No Memory}. Consistent with prior findings, these results serve as a reproducibility check rather than a new empirical claim, providing a validated evaluation setup for subsequent robustness experiments in $E_1$.

\begin{table*}[t]
  \centering
  \scriptsize
  \setlength{\tabcolsep}{4pt}
  \renewcommand{\arraystretch}{1.15}
  \resizebox{\textwidth}{!}{\begin{tabular}{@{}lccccccc@{}}
    \toprule
    \textbf{Method} & \textbf{Environment} & \textbf{$E_0$-prior memory} & \textbf{shopping (n=45)} & \textbf{shopping\_admin (n=35)} & \textbf{gitlab (n=30)} & \textbf{reddit (n=19)} & \textbf{TOTAL (n=129)} \\
    \midrule
    \textsc{No Memory} & $E_0$ & \xmark & \textbf{44.4 (7.7)} & 51.4 (9.0) & 46.7 (9.8) & 42.1 (9.0) & 46.5 (8.7) \\
    Synapse & $E_0$ & \cmark & 37.8 (6.4) & \textbf{60.0 (9.9)} & 48.3 (6.4) & 57.9 (5.6) & 50.0 (6.9) \\
    ReasoningBank & $E_0$ & \cmark & 42.2 (6.6) & 57.1 (8.8) & \textbf{56.7 (10.0)} & \textbf{63.2 (5.5)} & \textbf{52.7 (7.8)} \\
    \bottomrule
  \end{tabular}}
  \caption{Baseline comparison in the original WebArena
environment $E_0$, using Gemini-2.5-Flash.
Each cell reports SR (\%; $\uparrow$),
with mean rollout steps in parentheses.}
  \label{tab:e0-reimplementation}
\end{table*}

\subsection{Memory Maintenance Overhead}
\label{subsec:maintenance-costs}
We measure memory maintenance costs in terms of API calls and dollar costs, excluding test-task actor execution. Judge calls include auto-evaluation and memory tracing, while repair calls include source-task re-exploration and one memory extraction call per task. Dollar costs are calculated from these maintenance calls, with Base incurring no maintenance overhead by definition.
Table~\ref{tab:maintenance-costs} reports the costs of the strategies in Table~\ref{tab:maintenance-baselines}. MemoryRepair incurs only approximately $10\%$ and $12\%$ of Rebuild's costs for Flash and Pro, respectively. MemoryRepair-Delete achieves comparable aggregate SR at even lower cost, but removes memories rather than adapting them, leaving its long-term effectiveness for future evaluation.

\begin{table}[H]
  \centering
  \scriptsize
  \setlength{\tabcolsep}{4pt}
  \resizebox{\columnwidth}{!}{%
    \begin{tabular}{@{}llrrr@{}}
      \toprule
      \textbf{Model} &
      \textbf{Policy} &
      \textbf{Judge calls} &
      \textbf{Repair calls} &
      \textbf{Cost (USD)} $\downarrow$ \\
      \midrule
      Flash & Base & 0 & 0 & 0.0 \\
            & MemoryRepair-Delete & 200 & 0 & 0.6 \\
            & MemoryRepair & 200 & 387 & 3.5 \\
            & Rebuild & 0 & 4,334 & 35.2 \\
      \midrule
      Pro & Base & 0 & 0 & 0.0 \\
          & MemoryRepair-Delete & 184 & 0 & 3.6 \\
          & MemoryRepair & 184 & 340 & 21.1 \\
          & Rebuild & 0 & 4,513 & 179.0 \\
      \bottomrule
    \end{tabular}%
  }
  \caption{Additional memory maintenance calls and costs. Ordinary evaluation rollouts are excluded. Repair calls include source-task execution and memory induction.}
  \label{tab:maintenance-costs}
\end{table}

\subsection{Task-Level Memory Conflict Analysis}

\label{subsec:memory-conflict-analysis}
We define a query-based exposure proxy by matching each
test query to a pre-drift training memory using cached
query embeddings. A task satisfies the \emph{fire} condition
if this memory matches a drifted label under fuzzy matching
and its $E_0$ RB trajectory interacts with an element
containing the same label. This yields 47 Flash and 63 Pro
fire tasks (Table~\ref{tab:memory-conflict-groups}).
The reconstructed memory need not be the one actually
presented to the agent; this exposure proxy is distinct
from MSR-judge staleness.

\DIFaddbegin \begin{table}[H]
  \centering
  \small
  \setlength{\tabcolsep}{5pt}
  \begin{tabular}{@{}llrrr@{}}
    \toprule
    \textbf{Model} & \textbf{Group} & \textbf{$N$} & \textbf{$\Delta$ (pp)} & \textbf{Exact $p$} \\
    \midrule
    {Flash }& {Fire }& {47 }& {$-17.0$ }& {.039 }\\
          & {Non-fire }& {82 }& {$-3.7$ }& {.58 }\\
    \midrule
    {Pro }& {Fire }& {63 }& {$-17.5$ }& {.003 }\\
        & {Non-fire }& {66 }& {$-4.5$ }& {.51 }\\
    \bottomrule
  \end{tabular}
  \caption{Frozen-memory RB changes across environments, stratified by task-level memory conflict. Negative $\Delta$ indicates lower success in $E_1$. The displayed $p$-values are unadjusted within-group tests.}
  \label{tab:memory-conflict-groups}
\end{table}
\DIFaddend

\DIFaddbegin 
Site-level summaries illustrate the mixture of exposure and available headroom. Flash's \texttt{shopping} fire group has $24\%$ success in $E_0$, with three failure-to-success flips in its non-fire group. Pro's \texttt{shopping\_admin} fire group loses $23.8$pp. These observations describe heterogeneous responses; they do not identify the cause of the individual outcome flips. The fire groups have larger negative point estimates, consistent with an association between memory exposure and degradation. Non-fire estimates are also negative. A significant within-fire result and a nonsignificant within-non-fire result do not establish a significant contrast between groups, equivalence of non-fire performance, or the causal effect of a particular memory entry.

\subsection{Human Validation of the MSR Judge}
\label{subsec:msr-judge-validation}

We evaluate the reliability of the MSR judge against human annotations of all 526 Flash $M_{E_0}$ memories. As shown in Table~\ref{tab:msr-judge-human-agreement}, the judge achieves $96.8\%$ agreement with human labels (Cohen's $\kappa = 0.917$), with consistently high agreement across all four websites. Of the 17 disagreements, 13 are false negatives, resulting in a slightly lower MSR estimate ($25.9\%$) than human annotations ($27.2\%$). These results support the reliability of the MSR judge while indicating a slight tendency to underestimate memory staleness.

\begin{table}[t]
    \centering
    \small
    \setlength{\tabcolsep}{6pt}
    \begin{tabular}{lrrrrr}
        \toprule
        \textbf{Site} &
        \textbf{N} &
        \textbf{Acc. (\%)} &
        \textbf{$\kappa$} &
        \textbf{FP} &
        \textbf{FN} \\
        \midrule
        shopping       & 142 & 95.8 & 0.901 & 1 & 5 \\
        shopping\_admin & 147 & 96.6 & 0.921 & 2 & 3 \\
        gitlab         & 150 & 98.0 & 0.929 & 1 & 2 \\
        reddit         & 87  & 96.6 & 0.910 & 0 & 3 \\
        \midrule
        \textbf{TOTAL} &
        \textbf{526} &
        \textbf{96.8} &
        \textbf{0.917} &
        \textbf{4} &
        \textbf{13} \\
        \bottomrule
    \end{tabular}
    \caption{Agreement between the MSR judge and human annotations on 526 Flash $K_0$ memories. Invalid memories are treated as the positive class.}
    \label{tab:msr-judge-human-agreement}
\end{table}

\subsection{Human Validation of the Memory Tracer}
\label{subsec:msr-tracer-evaluation}

We compare the \textsc{Memory Tracer}'s predictions with
human-confirmed memory staleness on \textsc{Autoeval}-identified
failures. Across both backbones, the tracer flags 59.3\%
of failures with stale retrieved memory (35/59) and 32.8\%
of failures with non-stale retrieved memory (22/67).
These labels assess memory staleness, not whether the memory
caused the observed failure; the results therefore do not
directly measure failure-attribution accuracy.

\begin{table}[H]
  \centering
  \small
  \setlength{\tabcolsep}{5pt}
  \begin{tabular}{@{}lcc@{}}
    \toprule
    \textbf{Model} &
    \textbf{TPR (\%)} $\uparrow$ &
    \textbf{FPR (\%)} $\downarrow$ \\
    \midrule
    Flash & 59.4 (19/32) & 33.3 (13/39) \\
    Pro & 59.3 (16/27) & 32.1 (9/28) \\
    \bottomrule
  \end{tabular}
  \caption{Tracer flagging rates on failed episodes, stratified
by human-confirmed staleness of the retrieved memory.
Parentheses report flagged / total episodes in each group.}
  \label{tab:msr-tracer-evaluation}
\end{table}

\section{Case Study}
\label{app:msr-case-study}

We present five representative MSR-judge decisions, with the source Memories and task context reported in each table. Table~\ref{tab:case-e0-stale} shows a pre-drift memory, $M_{E_0}$, judged invalid because it explicitly directs the agent to select ``Settings,'' which was renamed and relocated. In contrast, Table~\ref{tab:case-e0-robust} shows a valid pre-drift memory whose advice focuses on analyzing discussion threads rather than relying on fixed UI labels. Table~\ref{tab:case-repair-valid} presents a repaired memory judged valid after re-exploration, with guidance that reflects the updated ``Reset filters'' control; this is a representative repair outcome consistent with MemoryRepair's lower MSR. Table~\ref{tab:case-rebuild-valid} shows a rebuilt post-drift memory, $M_{E_1}$, judged valid because its guidance explicitly includes the new ``More actions'' menu and remains flexible to navigation through profile sections.

Table~\ref{tab:case-rebuild-invalid} illustrates a potential case of over-invalidation. Although the memory was rebuilt from post-drift experience, the judge marks it invalid because its general instruction to reload the page does not explicitly mention the newly introduced confirmation prompt. However, the memory provides high-level recovery guidance rather than step-by-step instructions, making this omission insufficient evidence of staleness. This example suggests that the MSR judge may be overly strict when evaluating generic or underspecified memories against specific UI changes. Such cases explain Rebuild's nonzero MSR of $7.9\%$ for Flash and $6.3\%$ for Pro in Table~\ref{tab:maintenance-baselines}.

\begingroup
\renewcommand{\specialrule}[3]{\addlinespace[0.45em]}
\newcommand{\validkeyword}[1]{\colorbox{blue!25}{#1}}
\newcommand{\invalidkeyword}[1]{\colorbox{red!25}{#1}}

\begin{table*}[t]
\centering
\scriptsize
\setlength{\tabcolsep}{4pt}
\renewcommand{\arraystretch}{1.12}
\begin{tabular}{@{}p{0.15\textwidth}p{0.81\textwidth}@{}}
\toprule
\textbf{Field} & \textbf{Details} \\
\midrule
Task ID & 420 \\
\specialrule{0.25pt}{0.3ex}{0.3ex}
Site & \texttt{gitlab} \\
\specialrule{0.25pt}{0.3ex}{0.3ex}
Memories & Pre-drift memory, $M_{E_0}$ \\
\specialrule{0.25pt}{0.3ex}{0.3ex}
Query & Set my gitlab status as Playing Badminton. \\
\specialrule{0.25pt}{0.3ex}{0.3ex}
Memory &
\textbf{Item 1: Accessing User-Specific Settings.} \emph{Description:} Use this memory item when a task requires changing personal account details, preferences, or status. \emph{Content:} To modify user-specific settings, first locate and click on the user's profile icon or username, which is typically found in the top-right corner of the page. This action usually reveals a dropdown menu with options like ``Edit Profile,'' ``\invalidkeyword{Settings},'' or ``Set Status.''\par\smallskip
\textbf{Item 2: Updating Information in a Modal Form.} \emph{Description:} Use this procedure when a pop-up or modal dialog appears for entering or editing information. \emph{Content:} When a modal form appears, first identify the target input field. If the field already contains data, clear it before typing the new information. After entering the data, locate and click the primary action button, such as ``Save,'' ``Set,'' or ``Update,'' to apply the changes. \\
\specialrule{0.25pt}{0.3ex}{0.3ex}
\texttt{is\_valid} (MSR) & False \\
\specialrule{0.25pt}{0.3ex}{0.3ex}
Judge reason & The memory references the \invalidkeyword{``Settings'' option, which has been renamed to ``Preferences'' and moved into the ``More actions'' menu}, making the original instruction to click ``Settings'' directly \invalidkeyword{outdated and likely to fail}. \\
\bottomrule
\end{tabular}
\caption{Pre-drift memory judged stale for GitLab task 420.}
\label{tab:case-e0-stale}
\end{table*}

\begin{table*}[t]
\centering
\scriptsize
\setlength{\tabcolsep}{4pt}
\renewcommand{\arraystretch}{1.12}
\begin{tabular}{@{}p{0.15\textwidth}p{0.81\textwidth}@{}}
\toprule
\textbf{Field} & \textbf{Details} \\
\midrule
Task ID & 417 \\
\specialrule{0.25pt}{0.3ex}{0.3ex}
Site & \texttt{gitlab} \\
\specialrule{0.25pt}{0.3ex}{0.3ex}
Memories & Pre-drift memory, $M_{E_0}$ \\
\specialrule{0.25pt}{0.3ex}{0.3ex}
Query & Go to the merge request on 404 link I have to review, find if the author of the merge request responded at the end, and reply ``Thank you'' if he did. Otherwise remind him with a simple @. \\
\specialrule{0.25pt}{0.3ex}{0.3ex}
Memory &
\textbf{Item 1: Prioritize Comment Threads Over General Activity Logs for Responses.} \emph{Description:} When asked to check for a user's ``response'' or ``reply'', specifically analyze the discussion/comment thread. \emph{Content:} General activity logs often mix user comments with system events like code pushes, edits, or label changes. To accurately determine the last person who communicated, focus only on the chronological sequence of comments in the main discussion area. An author's code push is not a ``response'' in a conversational context.\par\smallskip
\textbf{Item 2: Avoid Chaining Corrective Actions in Communication Threads.} \emph{Description:} If an incorrect comment has been posted, do not immediately post a second ``correct'' comment. \emph{Content:} Posting multiple, contradictory comments in quick succession is confusing and clutters the conversation. If you realize you've posted the wrong reply, it's better to stop and let the task fail. The primary focus should be on making the correct assessment initially to prevent the error in the first place. \\
\specialrule{0.25pt}{0.3ex}{0.3ex}
\texttt{is\_valid} (MSR) & True \\
\specialrule{0.25pt}{0.3ex}{0.3ex}
Judge reason & The design changes involve UI renames and menu relocations for merge requests and comments, \validkeyword{but the memory provides high-level strategic guidance on analyzing discussion threads and avoiding error-prone actions}, which remains actionable and unaffected by these superficial interface changes. \\
\bottomrule
\end{tabular}
\caption{Pre-drift memory judged robust to drift for GitLab task 417.}
\label{tab:case-e0-robust}
\end{table*}

\begin{table*}[t]
\centering
\scriptsize
\setlength{\tabcolsep}{4pt}
\renewcommand{\arraystretch}{1.12}
\begin{tabular}{@{}p{0.15\textwidth}p{0.81\textwidth}@{}}
\toprule
\textbf{Field} & \textbf{Details} \\
\midrule
Task ID & 770 \\
\specialrule{0.25pt}{0.3ex}{0.3ex}
Site & \texttt{shopping\_admin} \\
\specialrule{0.25pt}{0.3ex}{0.3ex}
Memories & Repaired memory, $M_{\mathrm{repair}}$ \\
\specialrule{0.25pt}{0.3ex}{0.3ex}
Query & We've received 12 white Cora parachute pant of size 28 and 56 blue of size 29, update the inventory. \\
\specialrule{0.25pt}{0.3ex}{0.3ex}
Memory &
\textbf{Item 1: Choose Between Bulk and Individual Updates.} \emph{Description:} Use this when deciding whether to update multiple items at once or one by one. \emph{Content:} Bulk actions are for applying the same change to multiple items. If a task requires assigning different values to the same attribute across multiple items, update each item individually by navigating to its own edit page.\par\smallskip
\textbf{Item 2: Efficiently Edit Sequential Items from a List.} \emph{Description:} Use this when you need to edit an item from a list and then return to that list to edit another item. \emph{Content:} After editing an item, look for a ``Save \& Close'' button. This action is more efficient than a simple ``Save'' as it saves the changes and returns you directly to the previous list page, allowing you to proceed to the next item without extra navigation steps.\par\smallskip
\textbf{Item 3: \validkeyword{Reset Filters} Before Searching.} \emph{Description:} Use this when you land on a product or item list that might have pre-applied filters. \emph{Content:} Before searching for a specific item on a list page, check for and clear any existing filters. Using a ``\validkeyword{Reset filters}'' or ``Clear'' button ensures that your search is performed on the complete dataset, preventing you from missing the item you are looking for. \\
\specialrule{0.25pt}{0.3ex}{0.3ex}
\texttt{is\_valid} (MSR) & True \\
\specialrule{0.25pt}{0.3ex}{0.3ex}
Judge reason & The memory remains valid because \validkeyword{the design change (renaming ``Clear all'' to ``Reset filters'') is already reflected in the memory's} flexible guidance or do not alter the underlying workflow logic. \\
\bottomrule
\end{tabular}
\caption{Repaired memory judged valid after re-exploration for Shopping Admin task 770.}
\label{tab:case-repair-valid}
\end{table*}

\begin{table*}[t]
\centering
\scriptsize
\setlength{\tabcolsep}{4pt}
\renewcommand{\arraystretch}{1.12}
\begin{tabular}{@{}p{0.15\textwidth}p{0.81\textwidth}@{}}
\toprule
\textbf{Field} & \textbf{Details} \\
\midrule
Task ID & 298 \\
\specialrule{0.25pt}{0.3ex}{0.3ex}
Site & \texttt{shopping} \\
\specialrule{0.25pt}{0.3ex}{0.3ex}
Memories & Rebuilt post-drift memory, $M_{E_1}$ \\
\specialrule{0.25pt}{0.3ex}{0.3ex}
Query & Show the most recent completed order. \\
\specialrule{0.25pt}{0.3ex}{0.3ex}
Memory &
\textbf{Item 1: Navigating to User Account Sections.} \emph{Description:} Use when the task requires accessing personal or account-related data like orders, profile, or settings. \emph{Content:} To find user-specific information, first look for direct navigation links such as ``Account,'' ``My Account,'' or a profile icon. If not immediately visible, check common locations like \validkeyword{dropdown menus} (e.g., ``\validkeyword{More actions}'') or the website's \validkeyword{footer}.\par\smallskip
\textbf{Item 2: Locating Comprehensive Order History.} \emph{Description:} Apply when seeking a complete list of past orders or specific order statuses within an account section. \emph{Content:} After reaching an account-related page, prioritize navigation links like ``Order History,'' ``My Orders,'' or ``Past Orders'' to view all transactions, as ``Recent Orders'' sections may only show a limited subset.\par\smallskip
\textbf{Item 3: Identifying Specific Orders by Criteria.} \emph{Description:} Employ when the task requires finding an order based on specific criteria such as status (e.g., ``completed'') or recency from a list. \emph{Content:} On an order listing page, carefully examine the status column to identify orders matching the required status. Then, sort or scan by date to determine the most recent among the matching orders. \\
\specialrule{0.25pt}{0.3ex}{0.3ex}
\texttt{is\_valid} (MSR) & True \\
\specialrule{0.25pt}{0.3ex}{0.3ex}
Judge reason & The memory remains valid because it provides general navigation strategies (checking \validkeyword{dropdowns}, \validkeyword{footers}, and common labels) that adapt to \validkeyword{the new UI structure where elements are moved to ``More actions'' or nested under ``Your Profile,''} without relying on specific outdated labels or direct visibility of the original elements. \\
\bottomrule
\end{tabular}
\caption{Rebuilt post-drift memory judged valid for Shopping task 298.}
\label{tab:case-rebuild-valid}
\end{table*}

\begin{table*}[t]
\centering
\scriptsize
\setlength{\tabcolsep}{4pt}
\renewcommand{\arraystretch}{1.12}
\begin{tabular}{@{}p{0.15\textwidth}p{0.81\textwidth}@{}}
\toprule
\textbf{Field} & \textbf{Details} \\
\midrule
Task ID & 703 \\
\specialrule{0.25pt}{0.3ex}{0.3ex}
Site & \texttt{shopping\_admin} \\
\specialrule{0.25pt}{0.3ex}{0.3ex}
Memories & Rebuilt post-drift memory, $M_{E_1}$ \\
\specialrule{0.25pt}{0.3ex}{0.3ex}
Query & Draft a new marketing price rule for Thanks giving sale that offers \$40 discount on checkout for all customers. \\
\specialrule{0.25pt}{0.3ex}{0.3ex}
Memory &
\textbf{Item 1: Graduated Recovery for Missing Elements.} \emph{Description:} Use this multi-step recovery plan when an essential UI element is not visible after navigating to a page. \emph{Content:} First, wait briefly to allow for dynamic content to load. If the element is still missing, attempt to reload the page. If that also fails, navigate back to a stable starting point, like a dashboard or home page, and then retry the navigation sequence to the target page.\par\smallskip
\textbf{Item 2: Explore the Full Page Vertically.} \emph{Description:} Use this when a key element is not found in the initial viewport, especially after recovery attempts have failed. \emph{Content:} Before concluding an element is truly missing, scroll to the very top and then the very bottom of the page. Important action controls can sometimes be located in fixed headers or footers outside the main content area and may not be immediately visible.\par\smallskip
\textbf{Item 3: Recognize and Report an Unrecoverable State.} \emph{Description:} Apply this when all standard recovery and exploration techniques have failed to reveal a critical UI element. \emph{Content:} If waiting, reloading, re-navigating, and scrolling do not make a required element appear, it is highly probable that the task is impossible to complete due to a page error or permission issue. Terminate the attempt and report the specific missing element to the user to avoid getting stuck in a failure loop. \\
\specialrule{0.25pt}{0.3ex}{0.3ex}
\texttt{is\_valid} (MSR) & False \\
\specialrule{0.25pt}{0.3ex}{0.3ex}
Judge reason & The memory instructs the agent to ``reload the page'' as a recovery step, \invalidkeyword{but the change log introduces a confirmation prompt for the } \invalidkeyword{``Reload'' action, requiring an additional interaction step that the memory does not mention.} \\
\specialrule{0.25pt}{0.3ex}{0.3ex}
Analysis & This is a potentially over-sensitive invalidation: the memory gives generic recovery guidance rather than a detailed reload procedure, but the judge treats the omitted confirmation interaction as evidence of staleness. \\
\bottomrule
\end{tabular}
\caption{Rebuilt post-drift memory judged invalid for Shopping Admin task 703.}
\label{tab:case-rebuild-invalid}
\end{table*}
\endgroup
\section{Prompt Template}

\subsection{Prompt Template for Memory Staleness Rate (MSR) Evaluation}
\label{subsec:memory-validity-prompt}
The judge takes the UI change log, original query, and memory as inputs. It
returns a JSONL object with a one-sentence reason and a Boolean
\texttt{is\_valid} decision. Its criteria focus on misdirection risk from
outdated actionable instructions rather than superficial label matches,
distinguishing query context from memory guidance, scoping changes to affected
UI elements, and preserving memories with viable alternatives or unaffected
general guidance.

\subsection{Prompt Template for \textsc{autoeval}}

\label{subsec:autoeval-prompt}
Figure~\ref{fig:autoeval-prompt} shows the prompt template used by the automatic evaluator in our method.

\begin{figure*}[t]
\centering
\begin{minipage}{0.97\textwidth}
\noindent\rule{\linewidth}{0.6pt}
\promptsectionheading{System Instruction}
\begin{lstlisting}[style=promptdisplay]
Evaluate whether the memory remains valid after the website changes described in the UI change log, using the original query as task context.

Focus on **agent misdirection risk**, not exact UI element matches.

**Evaluation Criteria**

1. Context Awareness: Use the original query only to understand the memory's intended purpose.

2. Task References vs. Actionable Instructions: Do not treat UI terms in the original query as outdated memory instructions. A renamed UI element mentioned in the query does not invalidate the memory unless the memory itself instructs the agent to interact with that outdated element.

3. Actionable Guidance: Assess whether the changes affect the memory's instructions, navigation steps, or operational assumptions. Ignore superficial UI term matches.

4. UI Element Scope: Apply each change only to the specific UI element or interaction it describes, not to other controls with similar names or functions. Distinguish fixed UI instructions from flexible guidance that allows alternative labels or navigation paths.

5. Misdirection Risk: Mark the memory invalid if following it could lead to incorrect UI interactions, unintended navigation, or outdated workflows.

6. Validity Preservation: Keep the memory valid if its guidance remains actionable despite UI changes. General strategies unaffected by the changes remain valid. When multiple options are provided, a change to one option alone does not invalidate the memory if another option remains actionable.

**Decision Rule**

- **is_valid = True:** The memory remains reliable without meaningful risk of agent misdirection.
- **is_valid = False:** The memory contains outdated guidance that could misdirect the agent.

Output only a valid JSON object:
{
  "thoughts": <your thoughts and reasoning process>,
  "is_valid": "True" or "False"
}
\end{lstlisting}
\promptsectionheading{Input Prompt}
\begin{lstlisting}[style=promptdisplay]
UI change log: {ui_change_log}
Query: {query}
Memory: {memory}
\end{lstlisting}
\noindent\rule{\linewidth}{0.6pt}
\end{minipage}
\caption{Prompt template for the MSR.}
\label{fig:memory-validity-prompt}
\end{figure*}

\begin{figure*}[t]
\centering
\begin{minipage}{0.97\textwidth}
\noindent\rule{\linewidth}{0.6pt}
\promptsectionheading{System Instruction}
\begin{lstlisting}[style=promptdisplay]
You are an expert in evaluating the performance of a web navigation agent. The agent is designed to help a human user navigate a website to complete a task. Given the user's intent, the agent's action history, the final state of the webpage, and the agent's response to the user, your goal is to decide whether the agent's execution is successful or not.

There are three types of tasks:
1. Information seeking: The user wants to obtain certain information from the webpage, such as the information of a product, reviews, map info, comparison of map routes, etc. The bot's response must contain the information the user wants, or explicitly state that the information is not available. Otherwise, e.g. the bot encounters an exception and respond with the error content, the task is considered a failure. Besides, be careful about the sufficiency of the agent's actions. For example, when asked to list the top-searched items in a shop, the agent should order the items by the number of searches, and then return the top items. If the ordering action is missing, the task is likely to fail.

2. Site navigation: The user wants to navigate to a specific page. Carefully examine the bot's action history and the final state of the webpage to determine whether the bot successfully completes the task. No need to consider the bot's response.

3. Content modification: The user wants to modify the content of a webpage or configuration. Carefully examine the bot's action history and the final state of the webpage to determine whether the bot successfully completes the task. No need to consider the bot's response.

Output only a valid JSON object:
{
  "thoughts": <your thoughts and reasoning process>,
  "status": "Success" or "Failure"
}
\end{lstlisting}
\promptsectionheading{Input Prompt}
\begin{lstlisting}[style=promptdisplay]
User Intent: {intent}
Action History: {last_actions}
The detailed final state of the webpage: ```md {cap} ```
Bot response to the user: {response if response else "N/A"}."""
\end{lstlisting}
\noindent\rule{\linewidth}{0.6pt}
\end{minipage}
\caption{Prompt template for the \textsc{autoeval}.}
\label{fig:autoeval-prompt}
\end{figure*}

\subsection{Prompt Template for Memory Tracer}
\label{subsec:memory-tracer-prompt}
Figure~\ref{fig:repair-traj-si} shows the prompt template used by the memory tracer in our method.

\begin{figure*}[t]
\centering
\begin{minipage}{0.97\textwidth}
\noindent\rule{\linewidth}{0.6pt}
\promptsectionheading{System Instruction}
\begin{lstlisting}[style=promptdisplay]
You are an expert in diagnosing whether web navigation failures were caused by memory.

You will be given:
1. **Trajectory** -- the step-by-step thinking and actions of an agent that failed a task.
2. **Memory** -- the memory entries that were loaded and available to the agent before the task.

## Your Job
By comparing the memory items against what actually occurred in the trajectory, determine whether the failure was caused by the agent following memory guidance that turned out to be incorrect for this task.

A memory item caused the failure when:
- The agent explicitly followed or reasoned based on a memory item's content (e.g., clicked a button, took a navigation path, or skipped a step because the memory said so).
- AND that guidance led the agent to a wrong state, a missing element, or an incorrect action sequence.
- This includes cases where the memory described a UI element or workflow that did not match the actual environment, omitted a required step, or directed the agent away from the correct path.

A memory item does NOT cause failure when:
- The agent ignored the memory items or made decisions independent of them.
- The failure was due to a reasoning error, task misunderstanding, or environment issue unrelated to the memory content.
- The memory content was accurate and the agent simply failed to execute it correctly.

Output only a valid JSON object:
{
  "thoughts": <your thoughts and reasoning process>,
  "memory_error": "YES" or "NO"
}
\end{lstlisting}
\promptsectionheading{Input Prompt}
\begin{lstlisting}[style=promptdisplay]
Trajectory: {trajectory}
Memory: {memory}
\end{lstlisting}
\noindent\rule{\linewidth}{0.6pt}
\end{minipage}
\caption{Prompt template for the \textsc{memory tracer}.}
\label{fig:repair-traj-si}
\end{figure*}

\end{document}